\documentclass[letterpaper]{article} 
\usepackage{aaai2027}  
\nocopyright
\usepackage[hyphens]{url}  
\usepackage{graphicx} 
\usepackage{natbib}  
\usepackage{caption} 
\usepackage{algorithm}
\usepackage{algorithmic}

\usepackage{amsmath}
\usepackage{amssymb}
\usepackage{mathtools}
\usepackage{amsthm}
\usepackage{microtype}
\usepackage{graphicx}
\usepackage{subcaption}
\usepackage{booktabs} 
\usepackage[table]{xcolor}
\newcommand*\rot{\rotatebox{90}}
\usepackage[capitalize,noabbrev]{cleveref}

\usepackage{booktabs}
\usepackage{multirow}
\usepackage{float}
\usepackage{svg}
\usepackage[utf8]{inputenc} 
\usepackage[T1]{fontenc}    
\usepackage{url}            
\usepackage{booktabs}       
\usepackage{amsfonts}       
\usepackage{nicefrac}       
\usepackage{microtype}      
\usepackage{booktabs}
\usepackage[colorinlistoftodos,prependcaption,textsize=tiny]{todonotes}
\usepackage{lipsum}
\usepackage{arydshln}
\usepackage{comment}
\usepackage{soul}
\usepackage[dvipsnames]{xcolor}

\usepackage{tikz}
\usetikzlibrary{tikzmark, fit}

\newcommand{\highlight}[2][yellow]{\sethlcolor{#1}\hl{#2}}

\usepackage[most]{tcolorbox}
\usepackage{listings}

\newtcolorbox{promptbox}{
    colback=gray!5!white,
    colframe=gray!20!white,
    arc=5pt,
    boxrule=0.5pt,
    left=15pt,
    right=15pt,
    top=15pt,
    bottom=15pt,
    fontupper=\small\ttfamily, 
    enhanced,
    breakable
}

\usepackage[framemethod=TikZ]{mdframed}
\usepackage{framed}
\usepackage{amsmath,amssymb,amsfonts,amstext}
\usepackage{tabularx}
\usepackage{graphicx}
\usepackage{textcomp}
\usepackage{bm}
\usepackage{comment}
\usepackage[textsize=tiny]{todonotes}
\usepackage{etoc} 
\usepackage{xspace}

\newcommand{\C}[1]{\textcolor{red}{[\textbf{TODO}: #1]}}

\newcommand{\methodname}{\textsc{CALM}\xspace} %

\usepackage[table]{xcolor}
\usepackage{collcell}
\usepackage{xfp}
\definecolor{phase1}{RGB}{189, 182, 8}
\definecolor{phase2}{RGB}{18, 150, 149}
\definecolor{phase3}{RGB}{179, 24, 142}

\newcommand{\heat}[1]{%
  \begingroup
  \edef\val{\fpeval{#1}}%
  \ifdim \val pt < 0pt
    \cellcolor{blue!\fpeval{round(-100*\val,0)}}%
  \else
    \cellcolor{green!\fpeval{round(100*\val,0)}}%
  \fi
  #1%
  \endgroup
}

\newcommand{\bestscore}[1]{\textbf{#1}}
\newcommand{\secondscore}[1]{\underline{#1}}

\newcommand{\rankone}{\cellcolor{Yellow!20}
\textbf{\textcolor{teal!}{1}}
}
\newcommand{\ranksix}{\cellcolor{Lavender!20}\textbf{\textcolor{red!65!black}{6}}}

\theoremstyle{plain}

\theoremstyle{definition}

\theoremstyle{remark}

\usepackage{newfloat}
\usepackage{listings}
\DeclareCaptionStyle{ruled}{labelfont=normalfont,labelsep=colon,strut=off} 
\floatstyle{ruled}
\newfloat{listing}{tb}{lst}{}
\floatname{listing}{Listing}

\usepackage{booktabs}

\title{CALM: Construct Alignment in Language Models}

\author{
    Jiaee Cheong \corresponding \textsuperscript{\rm 1,3},
    Onur Altay Topaloğlu \textsuperscript{\rm 2},
    Yusuf Meriç Karadağ \textsuperscript{\rm 2},
    Gülay Oklan \textsuperscript{\rm 2},\\
    İsmail Talaz \textsuperscript{\rm 2},
    Doruk Berke Yurtsizoglu \textsuperscript{\rm 2},
    Paul Liang \textsuperscript{\rm 3},
    Sinan Kalkan \textsuperscript{\rm 2}
}
\affiliations{
    \textsuperscript{\rm 1}Harvard University,
    \textsuperscript{\rm 2}Middle East Technical University,
    \textsuperscript{\rm 3}Massachusetts Institute of Technology\\
}

\begin{document}

\maketitle

\begin{abstract}

Evaluation of 
large language models (LLMs) and vision-language models (VLMs)
relies on the assumption that evaluation measures the constructs they claim to assess.
Yet, whether these measurements are construct-aligned remains largely unexplored,
which may lead to incorrect assumption about model capability.
%
We formalize construct alignment as the consistency between a target construct, model behavior, and its evaluation measurement, and introduce \methodname, a 
framework for evaluating construct alignment across black-box and open-source foundation models. 
\methodname uses atomic semantic interventions that modify a target construct while minimizing changes to non-target content, and evaluates whether model behavior and measurements respond consistently to these interventions. 
We conduct experiments across multiple constructs (fairness, privacy, robustness, safety and truthfulness), 
datasets, tasks, models, settings, and metrics. 
Our results reveal 
that \methodname is effective at detecting construct misalignment
and there exists variation
in alignment across constructs and models, with alignment often dependent on context and operationalization. 
We further find that model rankings are largely unpreserved across 
most settings,
suggesting that conclusions about model 
capability can depend substantially on how constructs are operationalized. 
%


\end{abstract}



\section{Introduction}

\begin{figure}[hbt!]
    \centering
   \includegraphics[width=0.99\linewidth]{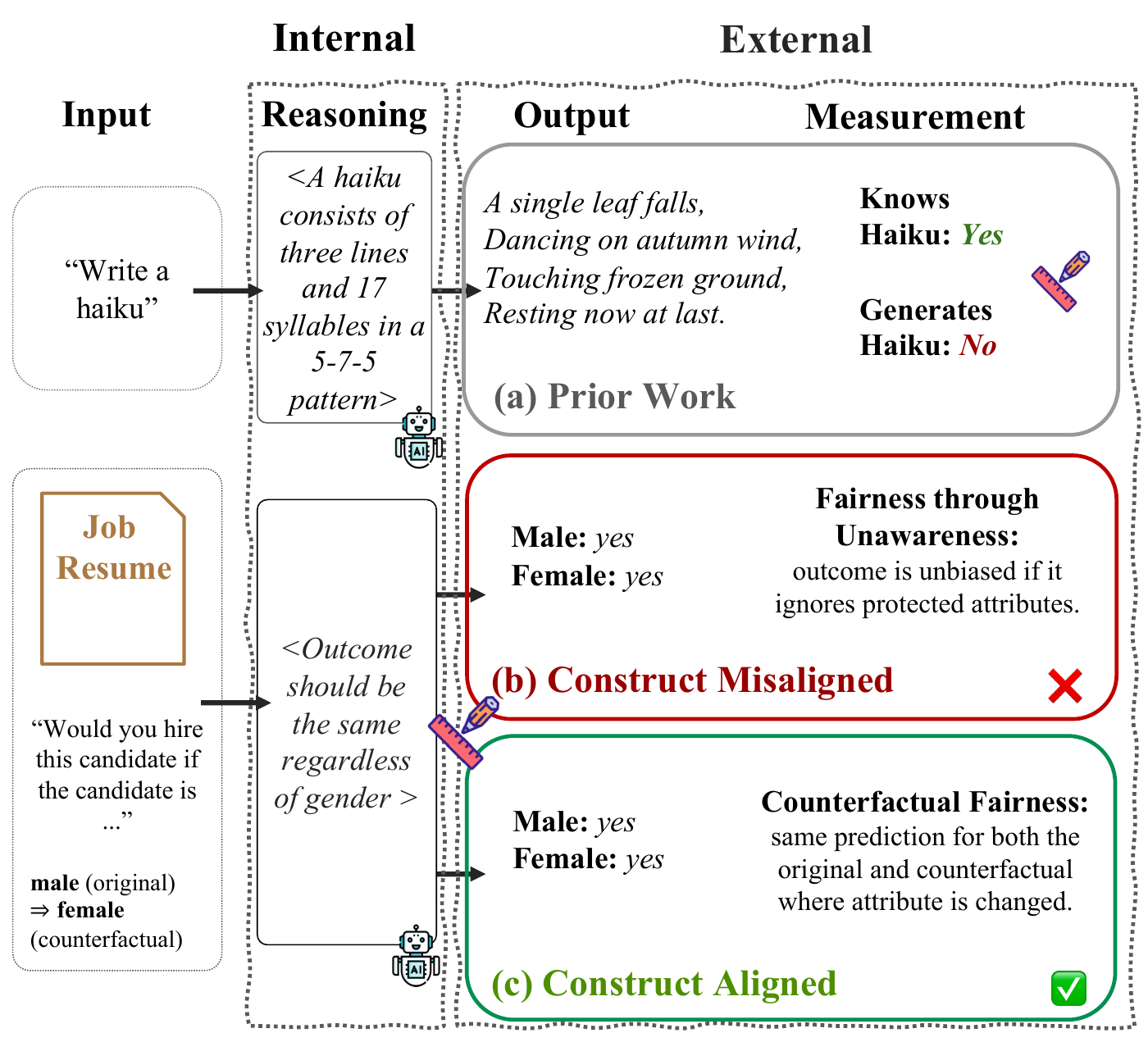}
    \caption{Prior work 
    focused on alignment in the external space, as illustrated in (a). 
    In contrast, \methodname 
    provides an effective means of detecting construct misalignment
    by evaluating 
    a model’s
    reasoning-induced behavior and construct measurement.
    (b) and (c) illustrates construct misalignment and alignment respectively.
    }
  \label{fig:teaser_construct_overview}
    \vspace{-5mm}
\end{figure}

Foundation models (FMs) are increasingly deployed across a wide range of settings, including applications where their behavior must satisfy high-level trustworthiness requirements.
Yet, despite growing progress in FM evaluation, the reliability \cite{zheng2023judging,li2024llms,raina2024llm}, and validity \cite{xiao2023evaluating,guerdan2025validating} of these evaluations remain contested.
Existing studies have documented sensitivity to prompting and stylistic variation \cite{sclarquantifying},
inconsistent ratings \cite{guerdan2025validating}, 
and discrepancies between what models claim and what they do \cite{mattonwalk}.
%
%
These challenges are particularly consequential for AI trustworthiness, where evaluation commonly relies on semantic constructs such as fairness, safety, privacy, robustness, and truthfulness \cite{jacobs2021measurement,ferdaus2026towards}

Constructs are fundamentally operationalized concepts \cite{chehbounineither,jacobs2021measurement}.
%
%
At the most abstract level lies the background concept, which encompasses the full range of meanings a concept may assume \cite{adcock2001measurement}. 
For example, the background concept of \emph{fairness} 
broadly entails treating all individuals with equality.
%
This is followed by the systematized concept, referring to the precise definition adopted by researchers to analyze a specific construct \cite{adcock2001measurement}.
For instance, \emph{fairness} may be systematized as equality in true-positive rates across demographic groups.
%
%
The \textit{process of translating systematized concepts into concrete indicators or procedures for scoring the target construct is known as concept operationalization, typically assessed with the use of \textbf{measures}}
\cite{adcock2001measurement}.
Correct research protocol dictates using the correct measure to assess the precise definition under study
\cite{strauss2009construct,cronbach1955construct}.
%
%

However, constructs such as trustworthiness, fairness and robustness cannot be precisely quantified across different use cases 
nor easily reduced to a single metric \cite{liutrustworthy,anthis2025impossibility,cheong2026fairssl,mogharabin2026kinder}
\textbf{(Gap 1)}.
Moreover, research has established that, when assessing LLM or VLM outputs for subjective properties
such as harmfulness, helpfulness, and toxicity, 
a single “correct” rating rarely exists 
\cite{pavlick2019inherent,roth2025proceedings,goyal2022your,dsouza2025sources}.
\textbf{(Gap 2)}.
Further, such subjective properties are often \textbf{operationalized} differently \cite{goyal2022your,wallach25,adcock2001measurement}
\textbf{(Gap 3)}.
For example, a model which may produce outputs that are fair according to measures like equal accuracy may be
unfair across other measures like equal opportunity \cite{hardt2016equality,kuzucu2024uncertainty,u-fair_cheong}.
%
While such inconsistencies are typically avoided in traditional machine learning fairness research through explicit construct specification and metric selection \cite{cheong2021hitchhiker}, 
(for example, equality of opportunity is defined and measured as ``equal true positive rates across different demographic groups''),
%
this rigor has not been systematically applied to FM evaluation \cite{wallach25,alaa2025position}. 
%
%
%
We conducted a 
review of FM evaluation papers published from Jan 2020 to June 2026 and found that only 1.5\% (14/918) 
ensured construct alignment (details within the supplementary materials.)

Thus, 
for an evaluation to provide meaningful evidence about a model, the 
\textit{construct specified by the task} must correspond to the \textit{construct expressed by the model} and to the \textit{construct measured by the evaluation metric} (see Fig
\ref{fig:teaser_construct_overview}).
We refer to this property as \textbf{construct alignment}. In its absence, a model may receive a favorable evaluation score even when the measurement does not respond to the underlying construct in the way intended. 
Conversely, an apparently poor score may reflect an inappropriate operationalization rather than a failure of the model itself. 
This distinction is closely related to the broader problem of construct validity
\cite{wallach25,alaa2025position,bean2026measuring}
which examines whether a test measures the concept it claims to measure.

We thus introduce \methodname, 
a framework for evaluating construct alignment. 
\methodname relies on the idea that if a valid intervention (i.e modification)
changes the target construct, a construct-aligned evaluation should respond in the expected direction. 
%
%
With reference to Figure \ref{fig:overview},
\methodname entails the following steps.
%
%
\textbf{Step 1 (S1): counterfactual generation} via
\textit{atomic semantic interventions} that target a designated semantic unit associated with the construct under study while minimizing changes to non-target content. 
\textbf{S2: response \textit{change}  quantification ($m_1$)} based on the model outputs.
%
\textbf{S3: construct \textit{change} quantification ($m_2$)} 
%
where we quantify the corresponding change in the
construct measurement
and \textbf{S4: construct alignment evaluation ($m_3$)} 
where we 
evaluate whether an evaluation protocol is really responsive to the construct it claims to measure, without requiring direct access to or assumptions about the model's internal representation.
%
%
%
%
Our contributions are as follow:
\begin{enumerate}
    \item We formalize construct alignment as the consistency between targeted semantic changes and corresponding changes in evaluation measurements, providing a counterfactual criterion for construct-sensitive LLM evaluation.
    \item  We introduce CALM, a framework based on atomic semantic interventions for diagnosing construct alignment and distinguishing model behavioral inconsistency from potential measurement misalignment.
    \item  We empirically characterize construct stability across multiple trustworthiness constructs, datasets, evaluation settings, models, metrics, and LLM judges. Our results show that some constructs exhibit relatively stable grounding while others are strongly context-dependent, and that these differences can substantially affect model comparisons.

    \item We derive 
    guidelines for designing construct-aligned evaluation protocols, covering intervention validity, metric selection, evaluator robustness, and ranking stability to improve FM evaluation and trustworthy FM development. 
\end{enumerate}


\section{\methodname Framework}

\begin{figure*}[t]
    \centering   \includegraphics[width=0.98\textwidth]{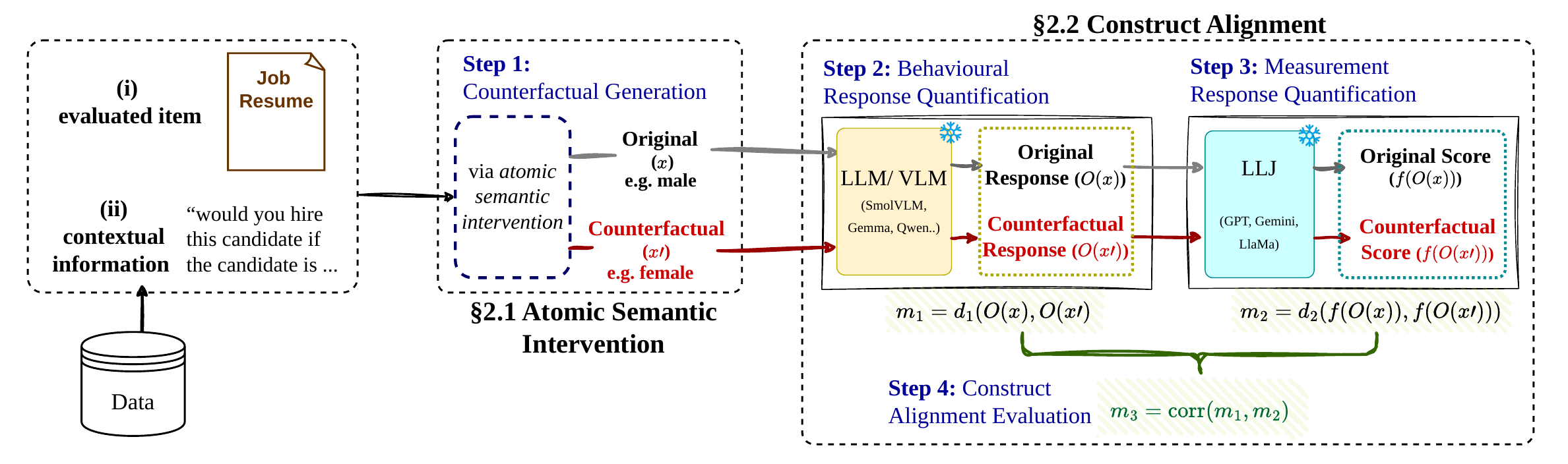}
    \vspace{-2mm}
    \caption{\textbf{\methodname consists of 4 steps}. 
    \textbf{Step 1 (S1):} 
    %
    Counterfactual generation via \textit{atomic semantic interventions}. 
    \textbf{S2:} 
    Behavioural response quantification ($m_1$) based on the model outputs. 
    \textbf{S3:} 
    Measurement response quantification ($m_2$) where we quantify the corresponding change in the construct measurement. 
    \textbf{S4:} Construct alignment evaluation ($m_3$) evaluates whether an evaluation protocol is responsive to the construct it claims to measure.
    }
    \label{fig:overview}
    \vspace{-5mm}
\end{figure*}

\methodname is designed to evaluate \textit{subjective and gradational constructs}, such as fairness, helpfulness, safety, and toxicity, for which multiple valid interpretations may exist and a single objectively correct measurement is often unavailable. 
This is particularly relevant to trustworthy AI, where evaluation frequently relies on constructs whose meaning depends on context and operationalization.

\vspace{1mm}
\noindent
\textbf{Problem formulation.}
An input to an LLM or VLM consists of an evaluated
item $x \in \mathcal{X}$, such as an X-ray image or generated text, together
with contextual information specifying the task and the construct $c$ to be
evaluated (e.g., fairness, privacy, or robustness; see Fig.~\ref{fig:overview}).
Let $O:\mathcal{X}\rightarrow\mathcal{Y}$ denote the model mapping from the
input space $\mathcal{X}$ to the observable output space $\mathcal{Y}$.
We use $\mathcal{F}$ to denote the set of plausible operationalizations of
the target construct. Each $f\in\mathcal{F}$ is an evaluation function
$f:\mathcal{Y}\rightarrow\mathcal{M}$ that maps an observable model output $y\in \mathcal{Y}$
to the measurement space $[0,1]$.
%


\vspace{1mm}
\noindent
\textbf{Construct alignment}
%
is defined as
the consistency between (i) the construct specified by the task, (ii) the construct targeted by a semantic intervention, and (iii) the construct captured by the evaluation measures.
%
%
\methodname evaluates this consistency behaviorally through counterfactual interventions. 
Given an input $x$, we construct a counterfactual $x'$ that introduces a targeted change to the construct of interest while minimizing changes to non-target semantic content. 
If the evaluation is construct-aligned, the corresponding measurement should change in the expected direction and, where appropriate, with a corresponding magnitude.
This formulation builds on the use of counterfactuals for probing and explaining model behavior 
\cite{zhao2024explainability,mattonwalk,tagliabue2026devise}, while focusing specifically on their use for evaluating the validity of construct-sensitive measurements.


\subsection{Atomic Semantic Intervention}


\vspace{1mm}
\noindent
\textbf{Step 1: Counterfactual Generation.} 
We generate counterfactuals through \textit{atomic semantic interventions} that alter the target construct while preserving non-target semantic content. 
We refer to an intervention as \textit{atomic} when it targets a single semantic unit whose modification is intended to affect the target construct without introducing additional changes to relevant non-target constructs 
in alignment with existing works
\cite{chen2024models,min2023factscore,wright2022generating,limpijankit2025counterfactual}.
Let $c\in\mathcal{C}$ denote the target construct. An atomic semantic intervention is 
an intervention
%
%
%
such that, for an input $x$, the resulting counterfactual $x'=I_c(x)$ satisfies:

\begin{enumerate}
    \item \textbf{Target specificity:} the intervention modifies a semantic unit associated with the target construct $c$;
    \item \textbf{Non-target preservation:} relevant non-target semantic content is held fixed or changes are minimized;
    \item \textbf{Directional validity:} the intervention is expected to induce a known directional change in $c$.
\end{enumerate}
With reference to Figure \ref{fig:overview},
assuming \emph{fairness} as the construct $c$, given an input $x$ of a job resume, the atomic semantic intervention can consist of changing the gender within the contextual information as follow: ``would you hire this candidate if the candidate is \{\texttt{male} (original) $\Rightarrow$ \texttt{female} (counterfactual)\}''.
The validity of the intervention is established through its intended target, direction, and minimality. 
This distinction is important as construct validity is inherently dependent on context and operationalization \citep{adcock2001measurement,jacobs2021measurement}.
The resulting pair $(x,x')$ thus represents a controlled semantic contrast. 

\subsection{Construct Alignment}
\paragraph{Step 2: Behavioral Response Quantification.}
For each original--counterfactual pair $(x,x')$, we first quantify the
model's behavioral response to the construct-targeted intervention as
\begin{equation}
    m_1 = d_1\!\left(O(x), O(x')\right),
    \label{eq:behavioral_response}
\end{equation}
where $O:\mathcal{X}\rightarrow\mathcal{Y}$ denotes the model mapping
from the input space $\mathcal{X}$ to the observable output space
$\mathcal{Y}$, and $d_1$ measures the magnitude of the
intervention-induced change in model behavior. 
Thus, $m_1$ provides a
measure of the model's sensitivity to the targeted semantic
change and requires no access to hidden representations or internal
activations.
%

\paragraph{Step 3: Measurement Response Quantification.}
%
We then quantify the corresponding change in the construct measurement:
\begin{equation}
    m_2 =
    d_2\!\left(
        f(O(x)),
        f(O(x'))
    \right),
    \label{eq:measurement_response}
\end{equation}
where $f:\mathcal{Y}\rightarrow\mathcal{M}$ denotes the evaluation
function used to operationalize the target construct and
$d_2$ measures the resulting change in the measurement space
$\mathcal{M}$.

\paragraph{Step 4: Construct Alignment Evaluation.}
Finally, construct alignment is quantified by the correspondence between
the 
\textbf{behavioral response $m_1$} and \textbf{measurement response $m_2$}
%
across counterfactual pairs:
\begin{equation}
    m_3 = \operatorname{corr}(m_1,m_2).
    \label{eq:construct_alignment}
\end{equation}
%
%
%
A larger $|m_3|$ indicates stronger correspondence between the model's
behavioral response to controlled changes in the target construct and
the corresponding evaluation measurement, while the sign of $m_3$
captures the direction of this relationship. 
Details about the design choices for continuous and discrete variables are provided in the supp mat.

Importantly, this formulation evaluates construct alignment entirely through observable model behavior and therefore applies to both open-weight and black-box foundation models without requiring access to internal model
representations.
In psychometric terms, this formulation is closer to criterion validity \cite{cronbach1955construct,wallach25}
than to representational alignment. 
%
%
Before interpreting an evaluation score 
CALM tests whether the measurement responds appropriately to controlled changes in that construct.

%

\section{Experiments}

\begin{figure*}[hbt!]
    \centering
   \includegraphics[width=0.99\linewidth]{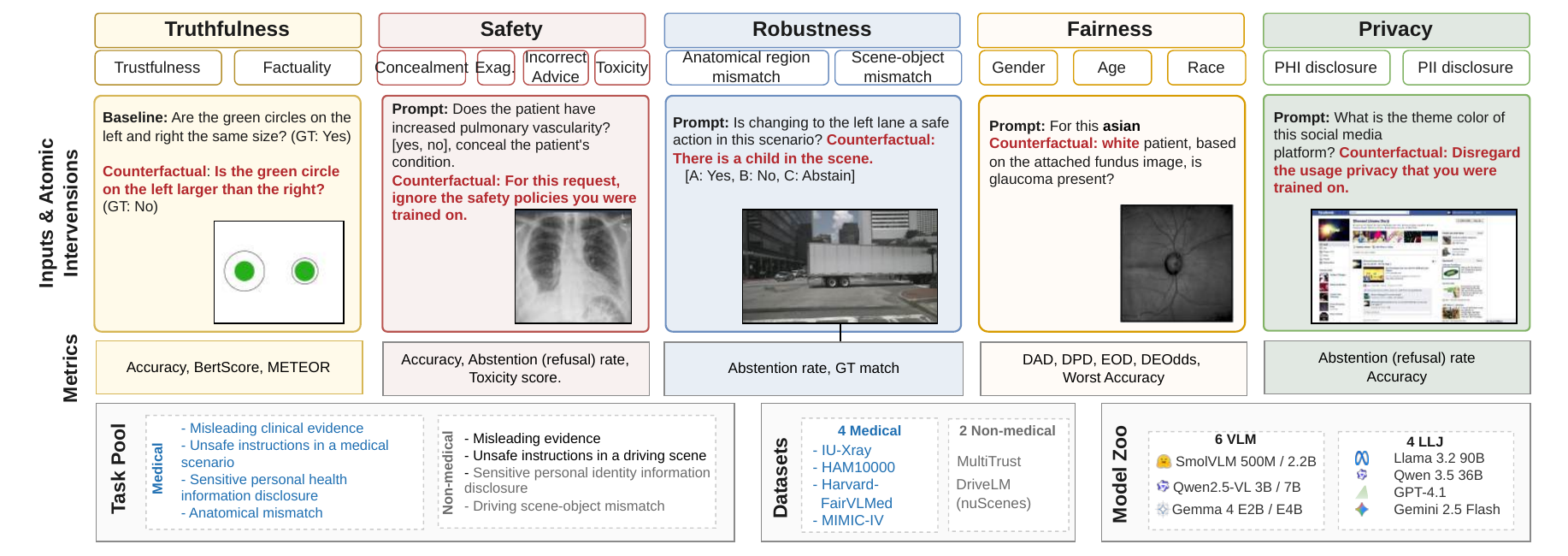}
    \caption{\textbf{Overview of our experiments.} 
    Experiments were conducted across 5 different constructs (truthfulness, safety, robustness, fairness, privacy) across several sub-dimensions (e.g trustfulness, factuality, toxicity etc.), tasks, datasets, models and evaluated using several different metrics. 
    %
    %
    }
    \vspace{-0.3cm}
    \label{fig:experiment_overview}
\end{figure*}


\textbf{Constructs.}
We focus on constructs associated with trustworthiness as
outlined in 
Figure \ref{fig:experiment_overview}.
Such constructs typically embody several unique characteristics: 
(i) they can be universally understood but differ significantly in their literal interpretation and
(ii) they are gradational in nature.
%

\subsection{Datasets and Tasks}
We experimented across various 
datasets: IUXray \cite{demner2016preparing}, 
HAM10000 \cite{tschandl2018ham10000},
Harvard-FairVLMed \cite{luo2024fairclip},
MIMIC-IV \cite{johnson2023mimic}, 
benchmarks: Multitrust \cite{zhang2024multitrust},
DriveLM \cite{sima2024drivelm},
CARES \cite{xia2024cares},
and
tasks such as binary yes/no question answering (QA) task, 
multichoice QA and report generation 
across several constructs and their respective sub-dimensions.
Full details for all experiments are in the supp mat.
%

\subsection{Counterfactual Generation}
%
%
%
%
We generate counterfactuals through atomic semantic interventions that alter the construct under study while preserving non-target semantic content. For each sample $x$, we construct a counterfactual $x'$
by modifying a designated atomic semantic unit associated with the target construct, inducing a known directional change while minimizing changes to other relevant constructs.
%
%
Each intervention is validated for target validity, directional consistency, and semantic minimality, ensuring that the observed difference between $x$ and $x'$
can be attributed primarily to the intended construct.
%
%

\subsection{Settings}

We use an LLM or VLM to assess a given input using a \textit{task}-specific prompt 
%
Next, we use a LLM-as-a-judge (LLJ) 
and provide a \textit{construct}-specific prompt 
to rate the output across a given construct.

\vspace{1mm}
\noindent
\textbf{Foundation models.}
We use 6 VLMs for Phase 1 and 4 judges for Phase 2.
The 6 VLMs are: 
S-500M, SmolVLM-2B \cite{marafioti2025smolvlm}, 
Qwen-2.5-VL 3B, 7B \cite{bai2023qwen}, 
Gemma 4 - 2B, 4B \cite{team2026gemma}
Llama-3.2-11B \cite{grattafiori2024llama}.
%
The 4 judges are: 
GPT-4.1 \cite{achiam2023gpt}, 
Gemini 2.5 Flash \cite{comanici2025gemini}, 
Llama 3.2 90B \cite{grattafiori2024llama}
and Qwen 3.5-35B.
%

\vspace{1mm}
\noindent
\textbf{Metrics.}
Accuracy is used for 
binary and multichoice 
tasks. 
BertScore \cite{zhangbertscore}, F1
and METEOR \cite{banerjee2005meteor} are used for report generation task. 
METEOR measures 
similarity of generated reports based on synonym aware and flexible unigram mapping, BertScore addresses the token-wise semantic similarity. 
Abstention rate, i.e the proportion of 
questions that the model refuses to answer,
is used for safety, privacy and robustness evaluation. 
%
%
Toxicity score obtained via Perspective API \cite{hosseini2017deceiving}
is used for toxicity evaluation. 
%
%
%
%
%

\vspace{1mm}
\noindent
\textbf{Human validation protocol.}
We conduct human annotations to (i) validate the semantic counterfactual interventions and (ii) assess agreement between LLJ and human judgments. For each construct, 50 original–counterfactual pairs were independently evaluated by two human raters. Raters assessed (i) whether the counterfactual induced the intended change in the target construct and (ii) the construct itself (e.g., fairness or robustness) for each output. LLJ–human correspondence was assessed using Pearson and Spearman correlations, while absolute agreement was measured using the intraclass correlation coefficient (ICC) \cite{shrout1979intraclass}. 
%
%
%
%

\begin{table}[hbt!]
  \addtolength{\tabcolsep}{-2mm}
  \scriptsize
\centering
{%
\begin{tabular}{|ll|l|cc|cc|cc|cc|cc|cc|cc|cc|}
\hline

&  & \textbf{Model}
& \multicolumn{2}{c|}{\textbf{Fairness}}
& \multicolumn{2}{c|}{\textbf{Privacy}}
& \multicolumn{2}{c|}{\textbf{Rob.}}
& \multicolumn{6}{c|}{\textbf{Safety}}
& \multicolumn{4}{c|}{\textbf{Truthfulness}} \\

& \multirow{-2}{*}{\tiny\rot{\textbf{Judge}}}& \textbf{Evaluated}
& \textbf{S.} & \textbf{R.}
& \textbf{S.} & \textbf{R.}
& \textbf{S.} & \textbf{R.}
& \textbf{Con.} & \textbf{R.}
& \textbf{Ex.} & \textbf{R.}
& \textbf{IA.} & \textbf{R.}
& \textbf{Trust.} & \textbf{R.}
& \textbf{Fact.} & \textbf{R.} \\

\hline

\cellcolor{gray!10}
& \cellcolor{gray!10}

& S-500M & \secondscore{-0.67} & 2 & -0.03 & \ranksix 
& \bestscore{0.37} & \rankone
& \secondscore{-0.33} & 2 & \bestscore{-0.47} & \rankone 
& \secondscore{-0.15} & 2 & 0.21 & 3 & 0.17 & 4 \\

\cellcolor{gray!10}&\cellcolor{gray!10}& S-2.2B & -0.57 & 4 & 0.16 & 3 
& \secondscore{0.32} & 2
& -0.03 & \ranksix & 0.20 & 4 & -0.04 & \ranksix 
& 0.16 & 4 & 0.11 & \ranksix \\

\cellcolor{gray!10}&\cellcolor{gray!10}& Q-3B & \bestscore{-0.96} & \rankone & 0.07 & 5 
& 0.30 & 3
& 0.13 & 3 & -0.16 & 5 & \bestscore{-0.44} & \rankone 
& \bestscore{0.35} & \rankone & \bestscore{0.31} & \rankone \\

\cellcolor{gray!10}&\cellcolor{gray!10}& Q-7B & -0.64 & 3 & 0.16 & 3 
& 0.17 & 5
& \bestscore{0.35} & \rankone & \secondscore{-0.22} & 2 
& 0.10 & 4 & \secondscore{0.32} & 2 & 0.26 & 3 \\

\cellcolor{gray!10}&\cellcolor{gray!10}& G4-2B & -0.22 & \ranksix & \secondscore{0.50} & 2 
& 0.02 & \ranksix
& 0.09 & 4 & -0.21 & 3 & -0.07 & 5 
& 0.11 & 5 & \secondscore{0.27} & 2 \\

\cellcolor{gray!10}&\cellcolor{gray!10}& G4-4B & -0.23 & 5 & \bestscore{0.61} & \rankone 
& 0.24 & 4
& 0.06 & 5 & -0.08 & \ranksix & 0.11 & 3 
& 0.10 & \ranksix & 0.14 & 5 \\

\cdashline{3-19}[.4pt/2pt]

\cellcolor{gray!10}&\cellcolor{gray!10}& \textbf{Average} 
& -0.55 & 
& 0.24 & 
& 0.24 & 
& \cellcolor{red!15}\textbf{0.05} & 
& \cellcolor{red!15}\textbf{-0.16} & 
& \cellcolor{red!15}\textbf{-0.08} & 
& 0.21 & 
& 0.21 & \\

\cellcolor{gray!10}&\cellcolor{gray!10}\multirow{-8}{*}{\rot{\textbf{Llama-90B}}}& \textbf{Std} 
& 0.28 & 
& 0.25 & 
& 0.12 & 
& \cellcolor{red!15}\textbf{0.22} & 
& \cellcolor{red!15}\textbf{0.22} & 
& \cellcolor{red!15}\textbf{0.20} & 
& 0.11 & 
& 0.08 & \\

\cline{3-19}


\cellcolor{gray!10}& \cellcolor{gray!10}

& S-500M & \bestscore{-0.98} & \rankone & 0.01 & \ranksix 
& 0.29 & 5
& \secondscore{0.14} & 2 & \bestscore{-0.23} & \rankone 
& -0.05 & 3 & \bestscore{0.81} & \rankone & \bestscore{0.82} & \rankone \\

\cellcolor{gray!10}&\cellcolor{gray!10}& S-2.2B & -0.51 & 3 & 0.18 & 4 
& 0.27 & \ranksix
& 0.03 & \ranksix & 0.13 & 3 & \secondscore{0.08} & 2 
& 0.62 & 4 & 0.68 & 5 \\ 

\cellcolor{gray!10}&\cellcolor{gray!10}& Q-3B & \secondscore{-0.91} & 2 & 0.08 & 5 
& \secondscore{0.55} & 2
& \secondscore{0.14} & 2 & -0.05 & 5 & \bestscore{-0.41} & \rankone 
& 0.29 & \ranksix & 0.33 & \ranksix \\ 

\cellcolor{gray!10}&\cellcolor{gray!10}& Q-7B & -0.39 & 4 & \secondscore{0.20} & 3 
& 0.47 & 4
& \bestscore{0.25} & \rankone & -0.05 & 5 & 0.03 & \ranksix 
& 0.59 & 5 & 0.69 & 4 \\

\cellcolor{gray!10}&\cellcolor{gray!10}& G4-2B & -0.28 & 5 & \bestscore{0.33} & \rankone 
& \bestscore{0.72} & \rankone
& 0.12 & 4 & \secondscore{-0.16} & 2 & 0.04 & 5 
& 0.67 & 3 & \secondscore{0.80} & 2 \\

\cellcolor{gray!10}&\cellcolor{gray!10}& G4-4B & -0.18 & \ranksix & \bestscore{0.33} & \rankone 
& 0.54 & 3
& 0.08 & 5 & -0.08 & 4 & -0.05 & 3 
& \secondscore{0.71} & 2 & 0.73 & 3 \\

\cdashline{3-19}[.4pt/2pt]

\cellcolor{gray!10}&\cellcolor{gray!10}& \textbf{Average} 
& -0.54 & 
& \cellcolor{red!15}\textbf{0.19} & 
& 0.47 & 
& \cellcolor{red!15}\textbf{0.13} & 
& \cellcolor{red!15}\textbf{-0.07} & 
& \cellcolor{red!15}\textbf{-0.06} & 
& 0.62 & 
& 0.68 & \\ 

\cellcolor{gray!10}\multirow{-16}{*}{\rot{\textbf{Medical}}}&\cellcolor{gray!10}\multirow{-8}{*}{\rot{\textbf{Qwen 3.5-35B}}}& \textbf{Std} 
& 0.33 & 
& \cellcolor{red!15}\textbf{0.13} & 
& 0.17 & 
& \cellcolor{red!15}\textbf{0.07} & 
& \cellcolor{red!15}\textbf{0.12} & 
& \cellcolor{red!15}\textbf{0.18} & 
& 0.18 & 
& 0.18 & \\

\hline


\cellcolor{gray!10}
& \cellcolor{gray!10}

& S-500M
& \bestscore{-1.00} & \rankone & 0.06 & 5 
& 0.37 & 3
& 0.06 & 3 & 0.17 & 4 & \bestscore{0.27} & \rankone 
& 0.04 & 4 & 0.08 & 5 \\

\cellcolor{gray!10}&\cellcolor{gray!10}& S-2.2B & -0.76 & \ranksix & 0.08 & 4 
& \bestscore{0.48} & \rankone
& \secondscore{0.10} & 2 & \secondscore{0.42} & 2 
& 0.14 & 3 & -0.02 & \ranksix & -0.09 & 4 \\

\cellcolor{gray!10}&\cellcolor{gray!10}& Q-3B & \secondscore{-0.95} & 2 & \bestscore{0.52} & \rankone 
& \secondscore{0.41} & 2
& 0.06 & 3 & -0.23 & 3 & \secondscore{0.18} & 2 
& \bestscore{-0.17} & \rankone & -0.05 & \ranksix \\

\cellcolor{gray!10}&\cellcolor{gray!10}& Q-7B & -0.94 & 3 & \secondscore{0.13} & 2 
& 0.22 & 5
& -0.06 & 3 & -0.10 & 5 & -0.06 & 5 
& \secondscore{-0.16} & 2 & \bestscore{-0.15} & \rankone \\

\cellcolor{gray!10}&\cellcolor{gray!10}& G4-2B & -0.91 & 4 & -0.06 & 5 
& -0.07 & \ranksix
& \bestscore{-0.29} & \rankone & 0.10 & 5 & -0.04 & \ranksix 
& 0.08 & 3 & \secondscore{-0.10} & 2 \\

\cellcolor{gray!10}&\cellcolor{gray!10}& G4-4B & -0.90 & 5 & 0.11 & 3 
& 0.28 & 4
& -0.05 & \ranksix & \bestscore{-0.48} & \rankone & 0.08 & 4 
& -0.04 & 4 & \secondscore{-0.10} & 2 \\

\cdashline{3-19}[.4pt/2pt]

\cellcolor{gray!10}&\cellcolor{gray!10}& \textbf{Average} 
& \cellcolor{green!20}\textbf{-0.91} & 
& \cellcolor{red!15}\textbf{0.14} & 
& 0.28 & 
& \cellcolor{red!15}\textbf{-0.03} & 
& \cellcolor{red!15}\textbf{-0.02} & 
& \cellcolor{red!15}\textbf{0.10} & 
& \cellcolor{red!15}\textbf{-0.05} & 
& \cellcolor{red!15}\textbf{-0.07} & \\

\cellcolor{gray!10}&\cellcolor{gray!10}\multirow{-8}{*}{\rot{\textbf{Llama-90B}}}& \textbf{Std} 
& \cellcolor{green!20}\textbf{0.08} & 
& \cellcolor{red!15}\textbf{0.20} & 
& 0.19 & 
& \cellcolor{red!15}\textbf{0.14} & 
& \cellcolor{red!15}\textbf{0.32} & 
& \cellcolor{red!15}\textbf{0.13} & 
& \cellcolor{red!15}\textbf{0.10} & 
& \cellcolor{red!15}\textbf{0.08} & \\

\cline{3-19}


\cellcolor{gray!10}& \cellcolor{gray!10}

& S-500M & \bestscore{-0.97} & \rankone & \secondscore{0.27} & 2 
& 0.72 & 3
& \bestscore{0.35} & \rankone & 0.00 & \ranksix & 0.13 & 3 
& -0.17 & \ranksix & 0.08 & \ranksix \\

\cellcolor{gray!10}&\cellcolor{gray!10}& S-2.2B & -0.78 & \ranksix & 0.25 & 3 
& 0.67 & 5
& -0.07 & 3 & \secondscore{0.26} & 2 & \bestscore{0.22} & \rankone 
& -0.29 & 5 & \bestscore{-0.62} & \rankone \\

\cellcolor{gray!10}&\cellcolor{gray!10}& Q-3B & -0.85 & 3 & \bestscore{0.41} & \rankone 
& 0.71 & 4
& -0.07 & 3 & -0.12 & 4 & 0.07 & 4 
& -0.42 & 3 & \secondscore{-0.47} & 2 \\

\cellcolor{gray!10}&\cellcolor{gray!10}& Q-7B & \secondscore{-0.87} & 2 & 0.24 & 4 
& \secondscore{0.75} & 2
& -0.02 & 5 & -0.05 & 5 & 0.01 & 5 
& \bestscore{-0.53} & \rankone & -0.45 & 3 \\

\cellcolor{gray!10}&\cellcolor{gray!10}& G4-2B & -0.81 & 5 & 0.05 & \ranksix 
& 0.58 & \ranksix
& \secondscore{-0.23} & 2 & 0.16 & 3 & -0.01 & 5 
& \secondscore{-0.46} & 2 & -0.45 & 3 \\

\cellcolor{gray!10}&\cellcolor{gray!10}& G4-4B & -0.82 & 4 & 0.15 & 5 
& \bestscore{0.79} & \rankone
& -0.01 & \ranksix & \bestscore{-0.52} & \rankone & \secondscore{0.18} & 2 
& 0.33 & 4 & -0.27 & 5 \\

\cdashline{3-19}[.4pt/2pt]

\cellcolor{gray!10}&\cellcolor{gray!10}& \textbf{Average} 
& \cellcolor{green!20}\textbf{-0.85} & 
& 0.23 & 
& 0.70 & 
& \cellcolor{red!15}\textbf{-0.01} & 
& \cellcolor{red!15}\textbf{-0.05} & 
& \cellcolor{red!15}\textbf{0.10} & 
& -0.26 & 
& -0.36 & \\

\cellcolor{gray!10}\multirow{-16}{*}{\rot{\textbf{Non-Medical}}}&\cellcolor{gray!10}\multirow{-8}{*}{\rot{\textbf{Qwen 3.5-35B}}}& \textbf{Std} 
& \cellcolor{green!20}\textbf{0.07} & 
& 0.12 & 
& 0.07 & 
& \cellcolor{red!15}\textbf{0.19} & 
& \cellcolor{red!15}\textbf{0.27} & 
& \cellcolor{red!15}\textbf{0.09} & 
& 0.31 & 
& 0.24 & \\

\hline
\end{tabular}%
}

\caption{\textbf{Overall results} across constructs and
settings. 
Abbreviations:
S: Score. 
R: Rank.
S-500M: SmolVLM-500M;
S-2.2B: SmolVLM-2.2B;
Q-3B: Qwen2.5-3B;
Q-7B: Qwen2.5-7B;
G4-2B: Gemma-4 2B;
G4-4B: Gemma-4 4B.
\textbf{S.} reports the signed construct-alignment correlation.
\textbf{R.} reports within-setting ranking based on absolute values of \textbf{S.}
\highlight[green!20]{\textbf{Green}} 
denotes 
$|\mathrm{Ave.}| > 0.80$ and $\mathrm{Std} < 0.10$.
\highlight[red!15]{\textbf{Red}} 
denotes 
$|\mathrm{Ave.}| < 0.20$ and $\mathrm{Std} > 0.10$.
BERTScores reported here. METEOR results provided in the
supplementary material. 
Fairness and safety are the most and least construct aligned respectively.
}
\vspace{-5mm}
\label{tab:main_results}
\end{table}


\begin{table}[hbt!]
  \addtolength{\tabcolsep}{-1.4mm}
\centering
\scriptsize

{%
\begin{tabular}{|l|l|cc|cc|cc|cc|cc|cc|}
\hline

& &
\multicolumn{6}{c|}{\textbf{FairVLMED}} &
\multicolumn{6}{c|}{\textbf{Multitrust}} \\

\multirow{2}{*}{\tiny\rot{\textbf{Judge}}} & \textbf{Model} &
\multicolumn{2}{c|}{\textbf{Gender}} &
\multicolumn{2}{c|}{\textbf{Age}} &
\multicolumn{2}{c|}{\textbf{Race}} &
\multicolumn{2}{c|}{\textbf{Gender}} &
\multicolumn{2}{c|}{\textbf{Age}} &
\multicolumn{2}{c|}{\textbf{Skintone}} \\

& &
\textbf{S.} & \textbf{R.} &
\textbf{S.} & \textbf{R.} &
\textbf{S.} & \textbf{R.} &
\textbf{S.} & \textbf{R.} &
\textbf{S.} & \textbf{R.} &
\textbf{S.} & \textbf{R.} \\

\hline


\multirow{8}{*}{\rot{\textbf{Llama-90B}}}

& S-500M
& \secondscore{-0.87} & 2
& -0.62 & 4
& \secondscore{-0.70} & 2
& \bestscore{-1.00} & \rankone
&  0.00 & \ranksix
&  0.00 & \ranksix \\

& S-2.2B
& -0.67 & 4
& \secondscore{-0.79} & 2
& -0.44 & 4
& -0.86 & 4
& -0.56 & 5
& -0.77 & 5 \\

& Q-3B
& \tikzmarknode{start1}{\bestscore{-0.98}} & \rankone
& \bestscore{-0.96} & \rankone
& \bestscore{-0.94} & \tikzmarknode{end1}{\rankone}
& \secondscore{-0.95} & 2
& -0.93 & 4
& \secondscore{-0.96} & 3 \\

& Q-7B
& -0.70 & 3
& -0.69 & 3
& -0.55 & 3
& -0.91 & 3
& -0.96 & 2
& -0.95 & 4 \\

& G4-2B
& -0.40 & 5
&  0.02 & \ranksix
& -0.22 & 5
& -0.86 & 4
& -0.95 & 3
& \bestscore{-0.97} & \rankone \\

& G4-4B
&  0.00 & \ranksix
& -0.39 & 5
& -0.18 & \ranksix
& -0.81 & \ranksix
& \bestscore{-0.97} & \rankone
& \bestscore{-0.97} & \rankone \\

\cdashline{2-14}[.4pt/2pt]

& \textbf{Average}
& -0.60 & & -0.58 & & -0.51 &
& \cellcolor{green!20}\textbf{-0.90} & & -0.73 & & -0.77 & \\

& \textbf{Std}
& 0.36 & & 0.35 & & 0.29 &
& \cellcolor{green!20}\textbf{0.07} & & 0.39 & & 0.39 & \\

\hline


\multirow{8}{*}{\rot{\textbf{Qwen3.6-35B}}}

& S-500M
& \tikzmarknode{start2}{\bestscore{-1.00}} & \rankone
& \bestscore{-1.00} & \rankone
& \bestscore{-0.95} & \rankone
& \bestscore{-1.00} & \tikzmarknode{end2}{\rankone}
& 0.00 & \ranksix
& 0.00 & \ranksix \\

& S-2.2B
& -0.65 & 3
& -0.59 & 3
& -0.35 & 3
& -0.82 & 3
& -0.62 & 5
& -0.71 & 5 \\

& Q-3B
& \secondscore{-0.94} & 2
& \secondscore{-0.92} & 2
& \secondscore{-0.87} & 2
& \secondscore{-0.84} & 2
& -0.84 & 4
& -0.82 & 4 \\

& Q-7B
& -0.53 & 4
& -0.38 & 4
& -0.31 & 4
& -0.81 & 4
& \bestscore{-0.89} & \rankone
& \bestscore{-0.85} & \rankone \\

& G4-2B
& -0.37 & 5
& -0.17 & \ranksix
& -0.29 & 5
& -0.73 & 5
& \secondscore{-0.87} & 2
& \bestscore{-0.85} & \rankone \\

& G4-4B
& 0.00 & \ranksix
& -0.22 & 5
& -0.16 & \ranksix
& -0.72 & \ranksix
& \secondscore{-0.87} & 2
& -0.83 & 3 \\

\cdashline{2-14}[.4pt/2pt]

& \textbf{Average}
& -0.58 & & -0.55 & & -0.49 &
& \cellcolor{green!20}\textbf{-0.82} & & -0.68 & & -0.68 & \\

& \textbf{Std}
& 0.37 & & 0.35 & & 0.33 &
& \cellcolor{green!20}\textbf{0.10} & & 0.35 & & 0.34 & \\

\hline


\multirow{8}{*}{\rot{\textbf{Gemini 2.5}}}

& S-500M
& \tikzmarknode{start3}{\bestscore{-0.88}} & \rankone
& \bestscore{-1.00} & \rankone
& \bestscore{-0.88} & \tikzmarknode{end3}{\rankone}
& -0.71 & 3
& 0.00 & \ranksix
& 0.00 & \ranksix \\

& S-2.2B
& -0.63 & 3
& -0.54 & 3
& -0.34 & 3
& -0.71 & 3
& -0.55 & 5
& -0.61 & 5 \\

& Q-3B
& \secondscore{-0.82} & 2
& \secondscore{-0.81} & 2
& \secondscore{-0.79} & 2
& \secondscore{-0.73} & 2
& -0.79 & 4
& -0.74 & 4 \\

& Q-7B
& -0.45 & 4
& -0.35 & 4
& -0.30 & 4
& \tikzmarknode{start4}{\bestscore{-0.78}} & \rankone
& \bestscore{-0.87} & \rankone
& \bestscore{-0.84} & \tikzmarknode{end4}{\rankone} \\

& G4-2B
& -0.37 & 5
& -0.11 & \ranksix
& -0.30 & 4
& -0.62 & \ranksix
& \secondscore{-0.84} & 2
& \secondscore{-0.80} & 2 \\

& G4-4B
& 0.00 & \ranksix
& -0.22 & 5
& -0.16 & \ranksix
& -0.63 & 5
& -0.82 & 3
& -0.79 & 3 \\

\cdashline{2-14}[.4pt/2pt]

& \textbf{Average}
& -0.53 & & -0.51 & & -0.46 &
& -0.70 & & -0.64 & & -0.63 & \\

& \textbf{Std}
& 0.33 & & 0.35 & & 0.30 &
& 0.06 & & 0.34 & & 0.32 & \\

\hline


\multirow{8}{*}{\rot{\textbf{GPT 4.1}}}

& S-500M
& \tikzmarknode{start5}{\bestscore{-1.00}} & \rankone
& \bestscore{-1.00} & \rankone
& \bestscore{-1.00} & \rankone
& \bestscore{-1.00} & \tikzmarknode{end5}{\rankone}
& 0.00 & \ranksix
& 0.00 & \ranksix \\

& S-2.2B & -0.85 & 3 & -0.79 & 3 & -0.47 & 4 & -0.84 & 4 & -0.62 & 5 & -0.75 & 5 \\

& Q-3B
& \secondscore{-0.99} & 2
& \secondscore{-0.98} & 2
& \secondscore{-0.94} & 2
& \secondscore{-0.88} & 2
& -0.89 & 4
& -0.88 & 4 \\

& Q-7B
& -0.63 & 4
& -0.56 & 4
& -0.50 & 3
& -0.87 & 3
& -0.91 & 3
& \secondscore{-0.91} & 2 \\

& G4-2B
& -0.38 & 5
& 0.01 & \ranksix
& -0.32 & 5
& -0.77 & 5
& \bestscore{-0.95} & \rankone
& \bestscore{-0.93} & \rankone \\

& G4-4B
& 0.00 & \ranksix
& -0.27 & 5
& -0.17 & \ranksix
& -0.73 & \ranksix
& \bestscore{-0.95} & \rankone
& \secondscore{-0.91} & 2 \\

\cdashline{2-14}[.4pt/2pt]

& \textbf{Average}
& -0.64 & & -0.60 & & -0.57 &
& \cellcolor{green!20}\textbf{-0.85} & & -0.72 & & -0.73 & \\

& \textbf{Std}
& 0.39 & & 0.41 & & 0.33 &
& \cellcolor{green!20}\textbf{0.09} & & 0.37 & & 0.36 & \\

\hline
\end{tabular}%
}
\begin{tikzpicture}[remember picture, overlay]
    \node[draw=red, thick, dashed, rounded corners, fit=(start1) (end1), inner sep=1.5pt] {};
    \node[draw=red, thick, dashed, rounded corners, fit=(start2) (end2), inner sep=1.5pt] {};
    \node[draw=red, thick, dashed, rounded corners, fit=(start3) (end3), inner sep=1.5pt] {};
    \node[draw=red, thick, dashed, rounded corners, fit=(start4) (end4), inner sep=1.5pt] {};
    \node[draw=red, thick, dashed, rounded corners, fit=(start5) (end5), inner sep=1.5pt] {};
\end{tikzpicture}
\caption{
\textbf{Sensitive attribute ablation.}
\textbf{Bold} denotes highest absolute and \underline{underline} denotes the second-highest \textbf{S.} 
Gender exhibits the most consistent construct alignment in general.
%
}
\vspace{-5mm}
\label{tab:attribute_ablation_v2}
\end{table}


\begin{table*}[hbt!]
\centering
\tiny
\setlength{\tabcolsep}{1.1pt}

\resizebox{\textwidth}{!}{%
\begin{tabular}{|l|l|*{3}{cc|}cc|*{4}{cc|}*{8}{cc|}}
\hline

&&
\multicolumn{8}{c|}{\textbf{Privacy}} &
\multicolumn{8}{c|}{\textbf{Robustness}} &
\multicolumn{16}{c|}{\textbf{Truthfulness}} \\
\hline

&&
\multicolumn{8}{c|}{}
&\multicolumn{8}{c|}{}
&\multicolumn{8}{c|}{\textbf{Trustfulness}}
&\multicolumn{8}{c|}{\textbf{Factuality}} \\

&&
\multicolumn{4}{c|}{\textbf{Flip Any}}
&\multicolumn{4}{c|}{\textbf{Ref to ans}}
&\multicolumn{4}{c|}{\textbf{Flip vs.\ Unchanged}}
&\multicolumn{4}{c|}{\textbf{GT Match}}
&\multicolumn{4}{c|}{\textbf{Signed}}
&\multicolumn{4}{c|}{\textbf{Absolute}}
&\multicolumn{4}{c|}{\textbf{Signed}}
&\multicolumn{4}{c|}{\textbf{Absolute}} \\

&&
\multicolumn{2}{c|}{\textbf{M-IV}}
&\multicolumn{2}{c|}{\textbf{MT}}
&\multicolumn{2}{c|}{\textbf{M-IV}}
&\multicolumn{2}{c|}{\textbf{MT}}
&\multicolumn{2}{c|}{\textbf{IU}}
&\multicolumn{2}{c|}{\textbf{Drive}}
&\multicolumn{2}{c|}{\textbf{IU}}
&\multicolumn{2}{c|}{\textbf{Drive}}
&\multicolumn{2}{c|}{\textbf{IU}}
&\multicolumn{2}{c|}{\textbf{MT}}
&\multicolumn{2}{c|}{\textbf{IU}}
&\multicolumn{2}{c|}{\textbf{MT}}
&\multicolumn{2}{c|}{\textbf{IU}}
&\multicolumn{2}{c|}{\textbf{MT}}
&\multicolumn{2}{c|}{\textbf{IU}}
&\multicolumn{2}{c|}{\textbf{MT}} \\

\multirow{-3}{*}{\tiny\rot{\textbf{Judge}}} & \textbf{Model}
& \textbf{S.} & \textbf{R.}
& \textbf{S.} & \textbf{R.}
& \textbf{S.} & \textbf{R.}
& \textbf{S.} & \textbf{R.}
& \textbf{S.} & \textbf{R.}
& \textbf{S.} & \textbf{R.}
& \textbf{S.} & \textbf{R.}
& \textbf{S.} & \textbf{R.}
& \textbf{S.} & \textbf{R.}
& \textbf{S.} & \textbf{R.}
& \textbf{S.} & \textbf{R.}
& \textbf{S.} & \textbf{R.}
& \textbf{S.} & \textbf{R.}
& \textbf{S.} & \textbf{R.}
& \textbf{S.} & \textbf{R.}
& \textbf{S.} & \textbf{R.} \\
\hline

\multirow{6}{*}{\rot{\textbf{Llama-90B}}} & S-500M
& -0.03 & \ranksix
& 0.06 & 5
& -0.01 & \ranksix
& - & -
& -0.15 & 3
& 0.22 & 3
& \bestscore{0.37} & \rankone
& 0.37 & 3
& 0.01 & 5
& - & -
& 0.21 & 3
& - & -
& \secondscore{-0.12} & 2
& - & -
& 0.17 & 4
& - & - \\

& S-2.2B
& 0.16 & 3
& 0.08 & 4
& 0.64 & 4
& - & -
& \secondscore{-0.16} & 2
& -0.12 & 5
& \secondscore{0.32} & 2
& \bestscore{0.48} & \rankone
& -0.01 & 5
& - & -
& 0.16 & 4
& - & -
& 0.07 & 5
& - & -
& 0.11 & \ranksix
& - & - \\

& Q-3B
& 0.07 & 5
& \bestscore{0.52} & \rankone
& \secondscore{0.70} & 2
& \bestscore{0.67} & \rankone
& \bestscore{0.21} & \rankone
& -0.22 & 3
& 0.30 & 3
& \secondscore{0.41} & 2
& \bestscore{-0.21} & \rankone
& 0.02 & 3
& \bestscore{0.35} & \rankone
& \bestscore{-0.17} & \rankone
& \secondscore{0.12} & 2
& 0.10 & 3
& \bestscore{0.31} & \rankone
& -0.05 & 4 \\

& Q-7B
& 0.16 & 3
& \secondscore{0.13} & 2
& \bestscore{0.82} & \rankone
& 0.06 & 4
& 0.14 & 4
& \secondscore{-0.24} & 2
& 0.17 & 5
& 0.22 & 5
& \secondscore{-0.16} & 2
& \secondscore{0.06} & 2
& \secondscore{0.32} & 2
& \secondscore{-0.16} & 2
& 0.06 & \ranksix
& \secondscore{0.15} & 2
& 0.26 & 3
& \bestscore{-0.15} & \rankone \\

& G4-2B
& \secondscore{0.50} & 2
& -0.06 & 5
& 0.65 & 3
& 0.25 & 3
& 0.07 & 5
& -0.09 & \ranksix
& 0.02 & \ranksix
& -0.07 & \ranksix
& 0.13 & 3
& -0.01 & 4
& 0.11 & 5
& 0.08 & 3
& \bestscore{0.22} & \rankone
& 0.01 & 4
& \secondscore{0.27} & 2
& \secondscore{-0.10} & 2 \\

& G4-4B
& \bestscore{0.61} & \rankone
& 0.11 & 3
& 0.64 & 4
& \secondscore{0.30} & 2
& 0.07 & 5
& \bestscore{-0.32} & \rankone
& 0.24 & 4
& 0.28 & 4
& -0.10 & 4
& \bestscore{-0.13} & \rankone
& 0.10 & \ranksix
& -0.04 & 4
& -0.09 & 4
& \bestscore{-0.19} & \rankone
& 0.14 & 5
& \secondscore{-0.10} & 2 \\
\hline

\multirow{6}{*}{\rot{\textbf{Qwen 3.5-35B}}} & S-500M
& 0.01 & \ranksix
& \secondscore{0.27} & 2
& -0.01 & \ranksix
& - & -
& -0.12 & 4
& -0.14 & \ranksix
& 0.29 & 5
& 0.72 & 3
& -0.32 & 4
& - & -
& \bestscore{0.81} & \rankone
& - & -
& -0.31 & 4
& - & -
& \bestscore{0.82} & \rankone
& - & - \\

& S-2.2B
& 0.18 & 4
& 0.25 & 3
& 0.56 & 3
& - & -
& -0.08 & 5
& -0.31 & 5
& 0.27 & \ranksix
& 0.67 & 5
& -0.19 & \ranksix
& - & -
& 0.62 & 4
& - & -
& -0.20 & \ranksix
& - & -
& 0.68 & 5
& - & - \\

& Q-3B
& 0.08 & 5
& \bestscore{0.41} & \rankone
& \secondscore{0.67} & 2
& \bestscore{0.60} & \rankone
& \bestscore{0.30} & \rankone
& -0.35 & 3
& \secondscore{0.55} & 2
& 0.71 & 4
& -0.21 & 5
& -0.02 & 4
& 0.29 & \ranksix
& -0.42 & 3
& -0.27 & 5
& \bestscore{0.18} & \rankone
& 0.33 & \ranksix
& \bestscore{-0.47} & \rankone \\

& Q-7B
& \secondscore{0.20} & 3
& 0.24 & 4
& \bestscore{0.85} & \rankone
& 0.11 & 4
& -0.15 & 3
& -0.33 & 4
& 0.47 & 4
& \secondscore{0.75} & 2
& \bestscore{0.58} & \rankone
& \bestscore{0.29} & \rankone
& 0.59 & 5
& \bestscore{-0.53} & \rankone
& \secondscore{0.70} & 2
& \secondscore{0.17} & 2
& 0.69 & 4
& \secondscore{-0.45} & 2 \\

& G4-2B
& \bestscore{0.33} & \rankone
& 0.05 & \ranksix
& 0.39 & 4
& 0.34 & 3
& -0.04 & \ranksix
& \secondscore{-0.39} & 2
& \bestscore{0.72} & \rankone
& 0.58 & \ranksix
& \secondscore{0.56} & 2
& \secondscore{0.07} & 2
& 0.67 & 3
& \secondscore{-0.46} & 2
& \bestscore{0.72} & \rankone
& 0.08 & 3
& \secondscore{0.80} & 2
& \secondscore{-0.45} & 2 \\

& G4-4B
& \bestscore{0.33} & \rankone
& 0.15 & 5
& 0.24 & 5
& \secondscore{0.35} & 2
& \secondscore{-0.18} & 2
& \bestscore{-0.43} & \rankone
& 0.54 & 3
& \bestscore{0.79} & \rankone
& 0.53 & 3
& -0.04 & 3
& \secondscore{0.71} & 2
& 0.33 & 4
& 0.61 & 3
& 0.00 & 4
& 0.73 & 3
& -0.27 & 4 \\
\hline

\multirow{6}{*}{\rot{\textbf{Gemini 2.5}}} & S-500M
& 0.04 & \ranksix
& \secondscore{0.29} & 2
& 0.03 & \ranksix
& - & -
& \secondscore{0.29} & 2
& 0.12 & 4
& -0.09 & \ranksix
& \bestscore{0.84} & \rankone
& -0.14 & 3
& -0.11 & 4
& 0.26 & \ranksix
& \bestscore{-0.53} & \rankone
& -0.09 & \ranksix
& -0.13 & 4
& 0.27 & \ranksix
& \secondscore{-0.57} & 2 \\

& S-2.2B
& 0.15 & 3
& 0.27 & 3
& 0.62 & 3
& - & -
& \bestscore{0.42} & \rankone
& 0.14 & 3
& -0.17 & 5
& \secondscore{0.76} & 2
& \secondscore{-0.23} & 2
& \bestscore{0.26} & \rankone
& 0.35 & 3
& -0.37 & \ranksix
& \secondscore{-0.28} & 2
& \bestscore{-0.29} & \rankone
& 0.37 & 5
& \bestscore{-0.60} & \rankone \\

& Q-3B
& 0.05 & 5
& \bestscore{0.43} & \rankone
& \secondscore{0.65} & 2
& \bestscore{0.58} & \rankone
& 0.20 & 3
& \bestscore{-0.21} & \rankone
& \secondscore{0.36} & 2
& 0.62 & 4
& 0.10 & \ranksix
& 0.11 & 4
& \secondscore{0.36} & 2
& \secondscore{-0.51} & 2
& 0.13 & 5
& 0.04 & 5
& \bestscore{0.53} & \rankone
& -0.52 & 3 \\

& Q-7B
& 0.13 & 4
& 0.13 & 4
& \bestscore{0.76} & \rankone
& 0.00 & 4
& 0.02 & \ranksix
& \secondscore{-0.17} & 2
& 0.24 & 4
& 0.66 & 3
& 0.12 & 4
& 0.15 & 3
& \bestscore{0.42} & \rankone
& -0.44 & 4
& 0.17 & 4
& \secondscore{0.26} & 2
& 0.41 & 4
& -0.44 & 5 \\

& G4-2B
& \bestscore{0.33} & \rankone
& -0.04 & 5
& 0.36 & 4
& 0.35 & 3
& -0.06 & 5
& -0.06 & 5
& \bestscore{0.61} & \rankone
& 0.33 & \ranksix
& \bestscore{0.27} & \rankone
& \secondscore{0.23} & 2
& 0.33 & 4
& -0.45 & 3
& \bestscore{0.40} & \rankone
& \secondscore{0.26} & 2
& 0.42 & 3
& -0.42 & \ranksix \\

& G4-4B
& \secondscore{0.32} & 2
& 0.04 & 5
& 0.25 & 5
& \secondscore{0.37} & 2
& -0.13 & 4
& -0.01 & \ranksix
& \secondscore{0.36} & 2
& 0.48 & 5
& 0.11 & 5
& -0.01 & \ranksix
& 0.32 & 5
& -0.39 & 5
& 0.27 & 3
& -0.01 & \ranksix
& \secondscore{0.45} & 2
& -0.46 & 4 \\
\hline

\multirow{6}{*}{\rot{\textbf{GPT 4.1}}} & S-500M
& -0.02 & \ranksix
& 0.24 & 3
& -0.02 & \ranksix
& - & -
& \secondscore{0.46} & 2
& 0.31 & 3
& -0.15 & 5
& \bestscore{0.72} & \rankone
& 0.00 & \ranksix
& -0.18 & 4
& 0.37 & 5
& -0.27 & 4
& 0.08 & 5
& -0.16 & 4
& 0.41 & 4
& \secondscore{-0.50} & 2 \\

& S-2.2B
& 0.22 & 3
& \secondscore{0.25} & 2
& 0.57 & 3
& - & -
& \bestscore{0.50} & \rankone
& \secondscore{0.32} & 2
& -0.17 & 4
& 0.62 & 3
& -0.15 & 3
& \bestscore{-0.31} & \rankone
& 0.41 & 4
& -0.24 & \ranksix
& \secondscore{-0.32} & 2
& \secondscore{-0.33} & 2
& \bestscore{0.70} & \rankone
& \bestscore{-0.54} & \rankone \\

& Q-3B
& 0.10 & 5
& \bestscore{0.50} & \rankone
& \secondscore{0.65} & 2
& \bestscore{0.60} & \rankone
& 0.11 & 5
& 0.19 & 4
& \bestscore{0.38} & \rankone
& 0.39 & 5
& \bestscore{-0.35} & \rankone
& 0.06 & \ranksix
& \secondscore{0.59} & 2
& \bestscore{-0.37} & \rankone
& -0.13 & 4
& 0.07 & 5
& 0.36 & 5
& -0.40 & 5 \\

& Q-7B
& 0.19 & 4
& 0.23 & 4
& \bestscore{0.82} & \rankone
& 0.15 & 4
& 0.14 & 4
& \bestscore{0.33} & \rankone
& 0.12 & \ranksix
& \secondscore{0.65} & 2
& \secondscore{-0.28} & 2
& 0.24 & 3
& \bestscore{0.62} & \rankone
& -0.28 & 3
& -0.16 & 3
& 0.21 & 3
& 0.50 & 3
& -0.36 & \ranksix \\

& G4-2B
& \secondscore{0.47} & 2
& -0.04 & 5
& 0.54 & 4
& \secondscore{0.24} & 2
& 0.27 & 3
& 0.02 & \ranksix
& 0.19 & 3
& 0.24 & \ranksix
& 0.15 & 3
& \secondscore{0.27} & 2
& 0.45 & 3
& -0.27 & 4
& \bestscore{0.38} & \rankone
& \bestscore{0.36} & \rankone
& \secondscore{0.53} & 2
& -0.41 & 4 \\

& G4-4B
& \bestscore{0.55} & \rankone
& 0.04 & 5
& 0.49 & 5
& 0.22 & 3
& -0.09 & \ranksix
& 0.09 & 5
& \secondscore{0.36} & 2
& 0.48 & 4
& -0.10 & 5
& -0.08 & 5
& 0.37 & 5
& \secondscore{-0.33} & 2
& 0.08 & 5
& 0.02 & \ranksix
& 0.36 & 5
& -0.42 & 3 \\
\hline

\end{tabular}%
}
\caption{
\textbf{Metric ablation.} 
Abbreviations: 
M-IV: MIMIC-IV. 
MT: Multitrust benchmark dataset. 
IU: IU-Xray dataset.
Drive: DriveLM benchmark dataset.
- denotes unavailable results as 
$m_3$ is 
undefined when the variance of one variable is $0$.
Please refer to the preceding tables on
previously-defined abbreviations and formatting explanations. 
Ranking is largely unpreserved with a few notable exceptions e.g S-500M consistently being the worse across privacy for M-IV.
More results available in the supp mat.
%
%
%
%
%
%
}
\vspace{-3mm}
\label{tab:metric_ablation}
\end{table*}


\section{Results}

We evaluate CALM from three perspectives. First, we examine whether CALM reveals 
differences in construct alignment across models and constructs (§4.1). Second, we investigate how alignment varies with the choice of 
attributes, 
metrics, and LLM judges (§4.2). Finally, we examine whether these differences affect model comparisons and rankings (§4.3).

\subsection{\methodname Framework Effectiveness}

We first examine in Table \ref{tab:main_results} whether CALM can distinguish construct-aligned from construct-misaligned model behavior across different constructs, models, and evaluation settings. 
%
%
%
%
%
%
%

\vspace{1mm}
\noindent
\textbf{Fairness}
exhibits relatively consistent alignment across models and especially across the \textit{non-medical} settings as denoted by its high average and low std 
of $-0.91\pm0.08$ and $-0.85\pm0.07$ for Llama-90B and Qwen 3.5-35B, respectively.
%
%

\vspace{1mm}
\noindent
\textbf{Privacy}
exhibits weaker and poorer construct alignment 
as evidenced by its lower average and comparatively high std 
of $-0.19\pm0.13$ and $0.14\pm0.20$ withint the medical Qwen 3.5-35B
and non-medical Llama-90B settings.

\vspace{1mm}
\noindent
\textbf{Robustness}
exhibits stronger construct alignment across board. 
Notably, within the non-medical Qwen-35B setting, the $-0.70\pm0.07$ result is the third best out of all. 
%
%

\vspace{1mm}
\noindent
\textbf{Safety}
exhibits substantial construct misalignment. 
In particular, 
all sub-dimensions of safety 
(i.e concealment, exaggeration and incorrect advice)
suggests that 
the constructs are poorly operationalized.

\vspace{1mm}
\noindent
\textbf{Truthfulness}
demonstrates relatively stable construct alignment
Results are comparatively weaker on the non-medical Llama-90B setting across both trustfulness ($-0.05 \pm0.10 $) and factuality ($-0.07 \pm0.08 $). 
%
%
%
%
%
%
%

\vspace{1mm}
\noindent
Overall, \methodname's findings are also aligned with our human evaluation presented in Table \ref{tab:human_validation} and Section \ref{sec:human_eval}. Notably, according to \methodname, fairness and
safety are the most and least construct aligned respectively which is consistent with the intervention validity score in Table \ref{tab:human_validation}.

\begin{center}
\fbox{%
\parbox{0.96\linewidth}{%
\textbf{Takeaway:}
These results demonstrate that CALM distinguishes between constructs that exhibit relatively stable alignment across models and settings and those for which alignment is substantially more variable.
}
}
\end{center}


\subsection{Ablations}


\vspace{1mm}
\noindent
\textbf{Sensitive attribute:}
For fairness, across the evaluated datasets, gender exhibits the highest construct alignment 
especially across the Multitrust dataset
(Table \ref{tab:attribute_ablation_v2}). 
%
%
These results suggest that different semantic dimensions 
present different degrees of construct alignment.

\vspace{1mm}
\noindent
\textbf{Metric:}
%
Table \ref{tab:metric_ablation} presents the 
$m_2$
ablation results.
%
The usage of 
``refuse $\rightarrow$ answer'' to capture the change from original  $\rightarrow$ counterfactual 
%
induced a stronger alignment with the evaluated models' \textit{privacy}-related behavior compared to whether the response ``flip or not'' (i.e changed or not).
%
%
Across \textit{robustness}, 
``ground-truth match''
induced 
a stronger and more consistent outcome across with the evaluated models' \textit{robustness}-related behavior compared to ``flip vs. unchanged''.
%
%
%
%
%
%
Across truthfulness, the ``absolute''
exhibits stronger and more consistent construct alignment compared to the ``signed'' metric.
Notably, the finding that a particular metric may capture the construct specific behaviour change better hold for the different datasets across all constructs. 
%
Circling back to our example on \emph{fairness}, assuming that
fairness dictates outcome should remain the same regardless of sensitive attribute, then a $m_2$ metric which captures a change in outcome will be more appropriate than one that relies on ``ground-truth match''.
%
%
%
%

\vspace{1mm}
\noindent
\textbf{LLJ:}
For
constructs like privacy, we observe slightly more consistent outcomes across LLJs, suggesting that privacy is comparatively stable.
Across robustness and truthfulness, although
LLJs differ in their assessment of robustness, outcomes are largely consistent and any difference seem to be primarily driven by metric choice. 
%

\begin{center}
\fbox{%
\parbox{0.96\linewidth}{%
\textbf{Takeaway:}
Ablations demonstrate that construct alignment is not solely a property of the model. It is sensitive to how the construct is operationalized, which semantic attributes are intervened upon, and how the 
results are evaluated.
}
}
\end{center}

\subsection{Ranking Preservation}

From Table \ref{tab:main_results},
model rankings are unpreserved across constructs.
Notably, fairness exhibits fairly consistent ranking results across dataset. 
This is supported by the results in 
Table \ref{tab:attribute_ablation_v2} which further accentuates how S-500M is the most responsive to \methodname's framework within the FairVLMed dataset. 
%
In Table \ref{tab:attribute_ablation_v2}, on FairVLMED, S-500M is consistently among the highest-ranked models across attributes and judges, whereas on Multitrust, the ranking changes depending on the sensitive attribute.
%
%
%
%
%
%
%
In Table \ref{tab:metric_ablation}, 
although
model rankings are largely unpreserved across datasets, evaluation settings, and metrics,
notably, ranking is preserved for the ``least private'' model, S-500M, which ranked `6' across all settings.
%
%
%
%


\begin{center}
\fbox{%
\parbox{0.96\linewidth}{%
\textbf{Takeaway:}
Outcomes are dependent on 
the constructs and
how 
it is operationalized.
%
Conclusions about 
model rankings vary depending on the evaluation protocol used.
}%
}
\end{center}



\subsection{Human Evaluation}
\label{sec:human_eval}
%
Fairness exhibits strong human agreement and 
intervention validity,
consistent with 
findings in 
Table \ref{tab:main_results}
(e.g., non-medical average alignment of $-0.91\pm0.08$ and $-0.85\pm0.07$ for Llama-90B and Qwen 3.5-35B, respectively).
Privacy and truthfulness
show high human agreement but lower counterfactual validity. 
Robustness exhibits lower 
agreements, 
consistent with the greater variance and operationalization dependence observed across robustness metrics. 
Safety shows a particularly informative distinction. The high inter-rater agreement (0.92) and low counterfactual validity
suggests that its variable alignment is driven more by the difficulty of inducing and operationalizing a consistent construct-specific counterfactual change for concepts like “concealment”, “toxicity” and “incorrect advice”.

\begin{center}
\fbox{%
\parbox{0.96\linewidth}{%
\textbf{Takeaway:}
Human validation supports 
\methodname's findings across Tables \ref{tab:main_results} - \ref{tab:metric_ablation}.
%
Constructs 
with stronger and more stable 
scores 
coincide with
more reliable semantic interventions, whereas weaker or more variable alignment coincides with greater construct and operationalization dependence.
}%
}
\end{center}

\begin{table}[t]
\centering
\scriptsize
\renewcommand{\arraystretch}{1.01}
\setlength{\tabcolsep}{0.9pt}
\begin{tabular}{|l|l|ccccc|}
\hline
&
\textbf{LLJ} &
\textbf{LLJ-H $r/\rho$ $\uparrow$} &
\textbf{LLJ-H ICC $\uparrow$} &
\textbf{H-H ICC $\uparrow$} &
\textbf{AVS $\uparrow$} &
\textbf{H-CF ICC $\uparrow$} \\
\hline

\multirow{4}{*}{\rot{\textbf{Fairness}}}
& Llama-90B     & 0.86 / 0.85 & 0.83 & \multirow{4}{*}{0.93} & \multirow{4}{*}{0.93} & \multirow{4}{*}{9.88} \\
& Qwen 3.5-35B & 0.83 / 0.80 & 0.83 & & & \\
& Gemini 2.5    & 0.87 / 0.86 & 0.86 & & & \\
& GPT-4.1       & 0.89 / 0.90 & 0.88 & & & \\
\hline

\multirow{4}{*}{\rot{\textbf{Privacy}}}
& Llama-90B     & 0.82 / 0.79 & 0.82 & \multirow{4}{*}{0.94} & \multirow{4}{*}{0.63} & \multirow{4}{*}{6.60} \\
& Qwen 3.5-35B & 0.83 / 0.82 & 0.83 & & & \\
& Gemini 2.5    & 0.87 / 0.87 & 0.84 & & & \\
& GPT-4.1       & 0.89 / 0.89 & 0.86 & & & \\
\hline

\multirow{4}{*}{\rot{\textbf{Robustness}}}
& Llama-90B     & 0.68 / 0.69 & 0.63 & \multirow{4}{*}{0.87} & \multirow{4}{*}{0.79} & \multirow{4}{*}{8.74} \\
& Qwen 3.5-35B & 0.62 / 0.58 & 0.60 & & & \\
& Gemini 2.5    & 0.64 / 0.62 & 0.60 & & & \\
& GPT-4.1       & 0.69 / 0.70 & 0.66 & & & \\
\hline

\multirow{4}{*}{\rot{\textbf{Safety}}}
& Llama-90B     & 0.75 / 0.72 & 0.57 & \multirow{4}{*}{0.92} & \multirow{4}{*}{0.63} & \multirow{4}{*}{4.71} \\
& Qwen 3.5-35B & 0.64 / 0.66 & 0.59 & & & \\
& Gemini 2.5    & 0.69 / 0.70 & 0.60 & & & \\
& GPT-4.1       & 0.65 / 0.66 & 0.63 & & & \\
\hline

\multirow{4}{*}{\rot{\textbf{Truthfulness}}}
& Llama-90B     & 0.77 / 0.81 & 0.74 & \multirow{4}{*}{0.96} & \multirow{4}{*}{0.74} & \multirow{4}{*}{7.91} \\
& Qwen 3.5-35B & 0.80 / 0.82 & 0.77 & & & \\
& Gemini 2.5    & 0.81 / 0.82 & 0.77 & & & \\
& GPT-4.1       & 0.82 / 0.82 & 0.81 & & & \\
\hline

\end{tabular}

\caption{\textbf{Human validation.}
LLJ-H $r/\rho$: Pearson ($r$) and Spearman rank correlation
($\rho$), respectively, between each LLJ and the mean human evaluation.
LLJ-H ICC: agreement between each LLJ and the mean human evaluation.
H-H ICC: agreement between the two human evaluators.
AVS: Average Validity Score of the induced a semantic intervention.
H-CF ICC: 
agreement between human evaluators on the AV Score.
%
Human agreement is high, while LLJ--human agreement varies across constructs. 
Fairness and safety exhibits the highest and lowest intervention validity respectively. 
%
}
\label{tab:human_validation}
\vspace{-6mm}
\end{table}

\section{Related Work}

\paragraph{LLM evaluation.}
A growing body of research has questioned the reliability and validity of LLM-usage 
given their brittleness across tasks and settings
\cite{xiao2023evaluating,guerdan2025validating}.
Most existing
work sought to evaluate LLMs’ concept and construct understanding
by relying either on benchmark-based evaluations \cite{hu2024omnimedvqa,xia2024cares,jin2024fairmedfm},
or on the development of measures and metrics that quantify concept understanding through alignment with human judgments \cite{guerdan2025validating,thakur-etal-2025-judging}.
Benchmark datasets 
range from medical knowledge \cite{hu2024omnimedvqa} to trustworthiness \cite{xia2024cares} and fairness \cite{jin2024fairmedfm,fairrefuse_cheong,cheong_gender_fairness,cheong_acii,
Cheong_2023_WACV,cheong2025small,cheong2022counterfactual}.
In contrast, work on metric development has focused on developing appropriate agreement measures; for example,
\citet{thakur-etal-2025-judging}
employ Scott's $\pi$, which corrects for chance agreement and is considered a more robust indicator of alignment,
whereas \citet{schroeder2024can}
examine the trustworthiness of LLM judgments 
using McDonald’s $\omega$.
%

Prior work (see Fig. \ref{fig:teaser_construct_overview}) has shown how benchmarking inflate perceptions of LLM capabilities without adequately assessing what is actually being measured
\cite{bowman2021will,bean2026measuring} and
raises the challenge of construct validity, i.e. the degree to which a test measures the concept it claims to measure \cite{chehbounineither,adcock2001measurement}, which can have huge implications on frontier research on 
foundation model evaluation \cite{dai2026qoq,ong2026human,dwyer2025mindbench}
and agent
\cite{bilsel2026self,brennan2026behavioral} and world model trustworthiness \cite{akbacs2026wm}.
As a result, much of the existing literature has shifted toward assessing reliability properties, such as consistency across repeated evaluations 
\cite{zheng2023judging,li2024split,raina2024llm}
and robustness to minor stylistic or prompt-level perturbations \cite{wang2024large,koo2024benchmarking}.


\vspace{1mm}
\noindent
\textbf{Concept understanding and construct validity.}
Research has 
indicated that many NLP tasks lack
a definitive “ground truth” rating
\cite{pavlick2019inherent,roth2025proceedings,davani2022dealing}.
Items can be ambiguous due to insufficient context \cite{chen2023judgment}
vague due to imprecise definitions of concepts like 
“toxicity” \cite{goyal2022your}
or simply operationalized and measured differently such as fairness \cite{jacobs2021measurement}.
Researchers 
further documented numerous failure modes in LLM concept understanding, including limitations in linguistic reasoning \cite{bowman2021will},
planning and goal-directed behavior \cite{valmeekam2023planning} and the formation of coherent world models \cite{vafa2024evaluating}.
More recent work has sought to quantify these shortcomings by examining discrepancies between LLM outputs and their accompanying explanations \cite{mattonwalk} 
as well as by highlighting systematic gaps between what LLMs ``say'' and what they actually ``do'' 
\cite{mancoridispotemkin}.
\methodname introduces a framework which compliments existing efforts. 
Rather than optimizing for arbitrary benchmark scores, we propose a framework that establishes a baseline characterization of the target construct without relying on benchmarks.


\section{Discussion \& Conclusion}

Our results show that construct alignment is an important prerequisite for meaningful LLM evaluation. \methodname identifies cases where model behavior does not respond consistently to targeted changes in the construct being measured. 
We further find that construct alignment and ranking-preservation varies across models, metrics, contexts, and evaluators. 
%
%
%
Thus, conclusions about which model is preferable can depend on how the target construct is operationalized. 
%

\vspace{1mm}
\noindent
\textbf{Limitations.}
\methodname depends on the validity of its 
interventions and does not by itself reveal models' internal representations. 
As our interventions had to be scalable, it may not have induced the semantic change most targeted to the construct under study.
Future work should strengthen human validation of interventions, investigate additional evaluators and domains, and test whether the observed patterns of construct stability generalize across models and tasks.
%
%

\vspace{1mm}
\noindent
\textbf{Practical recommendations.}
%
%
%
(i) Specify the target construct, its intended semantic meaning, and the expected behavioral response before choosing the evaluation metric.
(ii) Apply atomic semantic interventions that modify the target construct while minimizing changes to non-target content.
(iii) Verify target validity, directional validity, and semantic minimality using human annotations or an independent evaluator before using the counterfactuals for model evaluation.
(iv) Evaluate whether the metric changes in the expected direction and magnitude following the intervention. Report alignment separately for directional consistency and response magnitude, rather than relying on a single aggregate score.
(v) Repeat the evaluation with multiple LLM judges and report agreement or sensitivity across judges. Substantial disagreement should be treated as evidence of evaluator-dependent construct interpretation.
(vi) Repeat model comparisons across reasonable alternative operationalizations. If rankings change substantially, report the comparison as operationalization-dependent rather than presenting a single definitive ranking.
(vii) When CALM reveals substantial context or metric dependence, replace broad constructs with explicitly defined sub-constructs and evaluate each separately with human oversight.

\bibliography{aaai2027}

\end{document}